\documentclass[runningheads]{llncs}
\usepackage[T1]{fontenc}
\usepackage{graphicx}
\usepackage{amssymb}
\usepackage{amsmath}
\usepackage{hyperref}
\usepackage{xcolor}
\usepackage{todonotes}
\usepackage{verbatim}
\usepackage{booktabs}
\usepackage{multirow}

\usepackage{siunitx}

\begin{document}

\title{PERLE : A Rule-Based Interpretable Approach for Detecting Peer Effects}
\author{Hadhami Elouni\inst{1} \and
Nathalie Pernelle\inst{1} \and
Céline Rouveirol\inst{1} \and Guillaume Santini \inst{1} \and Noémi Berlin \inst{2}}
\authorrunning{H. Elouni et al.}
\institute{LIPN, UMR 7030, CNRS, Université Sorbonne Paris Nord, Villetaneuse, France \\
\email{\{firstname.lastname\}@lipn.univ-paris13.fr}
\and
EconomiX, UMR 7235, CNRS, Université Paris Nanterre, Nanterre, France\\
\email{nberlin@parisnanterre.fr}}
\maketitle
\begin{abstract}
Peer effects — the influence that individuals exert on one another's decisions within a social group — have attracted growing attention across economics, sociology, and computer science. Identifying such effects remains challenging, and one of the most widely used frameworks for this purpose is the linear-in-means model, which assumes that individuals are influenced linearly by the average characteristics and behavior of their peers. In this paper, we propose an alternative perspective grounded in first-order logic rule mining.

Given that no existing rule mining method is specifically designed to capture peer effects, we introduce tailored language biases and aggregate social predicates to reveal peer behavior in individual-level rules. We evaluate this approach on two real-world datasets: a microfinance dataset and a survey on medical students' specialty preferences prior to residency position selection. The rule-based approach is compared to the linear-in-means model and other baseline classifiers, in terms of predictive performance and its ability to capture peer effects.
\end{abstract}

\keywords{Peer effects  \and Rule mining   \and Social networks \and Language Biases}

\section{Introduction}
Peer effects\footnote{\scriptsize {The first author is funded by ANR ERMES (ANR-23-CE36-0009).}} can be defined as the impact that the behavior or characteristics of an individual's peers has on that individual's own behavior or decisions. In economics, peer effects are considered a key component of social interactions, whereby an individual's behavior, decision, or performance can be directly shaped by the actions or attributes of their peers.  Studies in economics have focused on the identification of peer effects, producing theoretical models that explain an individual's behavior as a function of both of the individual's characteristics, and of the characteristics of the group or groups to which she belongs \cite{bramoulle2020}, and showing  strong correlations between individuals' choices or behaviors (e.g. choice of transportation mode, food consumption, schooling performance) and those of his or her peers \cite{fortin2015peer,boucher2014peers,lambotte2023disentangling}.
 Discovering causal relationships is far more complex, since the existence of correlations does not, of course, demonstrate causal links. First, the observed correlation between an individual's choice and that of his peers may be caused by unobserved characteristics or by homophily \cite{Aral2009}. Second, the core difficulty in separating endogenous from contextual peer effects arises from the problem of simultaneity, which refers to the fact that individuals and their peers often make decisions at the same time, in response to each other.

In parallel, rule-mining approaches enable the generation of rule sets represented in first-order logic \cite{LajusGS20,Rudik18,CropperD22}, relying on representations that may use predicates describing the behavior and characteristics of peers to infer the value of a variable under study. While the econometric models provide global models,  the generated rules  may be specific to subpopulations identified in the rule premise.
However, existing rule mining approaches may generate rules that are not relevant for the study of the peer effect.

In this article, we propose a system, PERLE, that defines and uses declarative biases to identify rules relevant to this type of task. Such biases are generic enough to take into account social links properties such as symmetry, direct impact, or absence of named individuals, since the aim is not to study the influence of specific persons. Furthermore, aggregation variables are introduced in PERLE to capture the effect of a set of peers. Besides, we propose a test that detects hypothetical peer effects using the set of rules that can be discovered in the data graph.

 The evaluation of PERLE is conducted on two real datasets: the Banerjee dataset, which has been collected to study microfinance diffusion across villages in India \cite{Banerjee2013}, and a dataset originating from the MEDSPE project, describing the specialty preferences of sixth-year French medical students\footnote{ANR JCJC N°-21-CE26-0013-01, \url{https://www.medspe.fr/}}, that includes the description of peers with whom students have affinities. We show that the defined rule-based approach and the statistical approach achieve relatively good predictive performances, with a competitive advantage to the rule-based approach, and reach coherent conclusions regarding peer effect detection.

\section {State of the Art}
\label{sota}
\noindent\textbf{Econometric Approaches to Study Peer Effects} :
 Various approaches have been developed in econometrics in an attempt to evaluate the effect of peers. Originally, approaches focused on studying the value of a study variable in different groups of individuals stratified according to a criterion, such as a city of residence, or a classroom \cite{Manski1993}. However, individuals, even those belonging to the same group, generally have distinct sets of peers, with whom they potentially maintain  (non)-symmetrical links. This leads researchers to consider more precisely the network of interactions of each individual (e.g. networks of friends or social networks). As a consequence, more  recent models take into account the idiosyncratic peers' group of each individual.
 Hence, as opposed to \cite{Manski1993}, who highlights the inherent identification challenges without providing a general empirical solution to disentangle these effects, \cite{bramoulle2009}'s approach can model the respective impact on individuals' choice of one's own characteristics and different types of peer effects by distinguishing the respective impacts of peers' choices and peers' characteristics.
 Other approaches may also rely on randomly formed networks or on panel data, which allow researchers to distinguish between time-invariant characteristics and evolving components of peer effects.  In the context of this article, we do not consider panel data and we focus on non-evolving observations derived from real interaction networks. \\

\noindent\textbf{Rule Discovery Approaches} : In symbolic machine learning and relational data mining, various approaches for discovering (approximate) rules (i.e., If-Then rules) based on first-order logic have been developed. These approaches can predict the value of a study variable (i.e., a class) for an individual based on graph data. The languages used in some of these approaches (restrictions of predicate logic) can explicitly represent interactions between individuals and can thus model peer effects.

In particular, Inductive Logic Programming (ILP) has focused on learning rules within restrictions of predicate logic.
The goal was to make supervised learning systems generic and easily adaptable to specific data  \cite{tilde,CropperD22}. In this context, a \textit{language bias} defines the space of hypotheses explored and potentially output by the learning algorithm. Syntactic restrictions defining which rules are of interest include for instance how many atoms are allowed in the rule body, the number of existential variables and/or admissible relationships between variables (e.g., path lengths between the target variable occurring in the head of the rule and an existential variable that occurs in the body of the rule only), or even second-order schemas for relevant rules~\cite{CropperD22}.
When biases are declarative, it is easy to adjust and to transfer them for solving similar problems.

More recent approaches, stemming from rule mining in graph data, are more general and vary in expressiveness (e.g., rules limited to paths in graphs \cite{Yang2016-ontological-pathfinding,Anyburl}, rules including constraints on numerical values of predicates \cite{Nassiri23}, or negative rules  \cite{Rudik18}), but they offer few configurable language biases for specific domains. AMIE3 \cite{LajusGS20} is a top-down rule discovery system that generates all connected and closed rules satisfying different configurable language biases, which relate to the presence of constants, the number of atoms in the premise of the rules, or the predicates that can be used.

To our knowledge, there are no rule mining approaches specifically dedicated to peer effects. In this paper, we focus on predictive approaches that take network links into account.

\section {Rule-Mining-Based Approach : PERLE}
We present \textit{PERLE} (Peer Effect Rule LEarning), a rule-mining-based approach for detecting peer effects in social networks. The objective is to determine whether the behaviour and characteristics of individuals connected via a social link influence an individual's own behaviour. We focus on predicting a categorical study variable $\mathit{Var}$ taking values in a finite set of classes $\{C_1, \ldots, C_k\}$, where each $C_i$ represents a possible outcome (e.g., adopting a behaviour or belonging to a group of interest).

\subsection{Definitions}
We introduce the key concepts used throughout this paper, starting from the data representation and building up to the rule-based formalism.

\begin{definition}{\bf Social Data Graph.}
 We consider a RDF data graph of social data $\mathcal{G}$ which can be represented as an n-tuple $(\mathcal{I}, Ind,\mathcal{P}, P_{Social},\mathcal{L}, \mathcal{F})$ where $\mathcal{I}$ denotes the set of entities, $Ind \subset \mathcal{I}$
denotes the set of persons or households, $\mathcal{P}$ represents the set of predicates, $P_{Social} \subset \mathcal{P}$ is the subset of predicates representing \textbf{social links}  between persons or households, and where $\mathcal{L}$ represents the literal values (e.g. numbers, strings).
 \end{definition}

\begin{definition}{\bf Horn rules} A Horn rule $r: \mathcal{B} \Rightarrow {H}$ is a first-order logic formula where the \textit{body} of the rule $\mathcal{B}$ is a conjunction of atoms $B_{1},..., B_{n}$ (i.e., predicates $B_i(X,Y)$ where $X$ and $Y$ are variables or constants), and the \textit{conclusion} or \textit{head} of the rule, namely
$H$ consists of a single atom.

\noindent A rule is \textit{closed} if each variable appears at least twice in the rule. A rule is \textit{connected} if all atoms are transitively connected, and two atoms are \textit{connected} if they share at least one variable.\\
\end{definition}

\begin{definition}{\bf Predictions}. Given a rule $r : B \Rightarrow H$ and a substitution of the
rule $\sigma(r)$, $\sigma(H)$ is a prediction for $r$ if all the atoms of $\sigma(B)$ belong to the knowledge
graph $\mathcal{G}$. In our setting, a prediction is correct if $\sigma(H) \in \mathcal{F}$.
\end{definition}

Various metrics have been defined to estimate the quality of such rules, including or excluding the Open World Assumption (OWA) \cite{LajusGS20}. The support $supp$ is the number of correct predictions made by a rule $r$.

The PCA (Partial Completeness Assumption) confidence $pca_{conf}$ of a rule $r$ measures the precision of the rule under the Open World Assumption (OWA), i.e., the ratio of correct predictions to the total number of correct and incorrect predictions made by the rule.

 $$pca\_conf(r) = \frac{supp(r)}{ |\{(X,Y) : \exists Y^{\prime} : \mathcal{B}\wedge H(X, Y^{\prime})\}|}$$

In OWA, incorrect predictions are determined based on the functional nature of the relation appearing in the conclusion \cite{LajusGS20}: if the relation expressed in $H$ is more functional than inverse functional, any new inferred value of the second argument belongs to counterexamples.

\subsection{ Simple and Social Rules}
\label{sec:aggregate_predicates}

A rule that contains at least one social link in the body is called a \textit{social rule} (i.e there exists at least one   $B_i \in P_{Social}$),  while a rule that does not contain any social link will be referred to as a \textit{simple rule}.

A social rule typically assumes that the existence of a single peer, or a specified subset of peers, exhibiting a given behavior, is sufficient to infer an individual’s own behavior. However, such rules cannot account for the group-level behaviour of an individual's peers. Nevertheless, econometric approaches such as \cite{lambotte2023disentangling} suggest that individuals may adopt the behavior of the majority of their peers in order to conform to the norm defined by their social group.

To address this limitation, we compute, for each individual, the proportion of peers belonging to a class \(C_i\) (i.e., a value of the study variable\(\mathit{Var}\)), and define thresholded aggregate predicates.
Thresholds for each class $C_i$ are expressed as percentages of peers having
the value $C_i$ for $\mathit{Var}$, and are chosen to split the set of individuals into $n$ equal bins.
When two thresholds $\alpha_1$ and $\alpha_2$ partition the distribution into three disjoint bins, this leads to two binary predicates
$P\text{\_}\mathit{Var}\text{\_}C_i\text{\_}gt\alpha_1$ and
$P\text{\_}\mathit{Var}\text{\_}C_i\text{\_}gt\alpha_2$, with $P \in P_{\mathit{Social}}$ (e.g. $\mathit{hasFriend\_speak\_English\_gt20}$ is true of $X$ if and only if at least $20\%$ of $X$'s friends speak English, instantiating $P{=}\mathit{hasFriend}$, $\mathit{Var}{=}\mathit{speak}$, $C_i{=}\mathit{English}$, $\alpha{=}20$).

Such predicates can be used in the rule body to capture the global behavior of peers. A rule that contains such an aggregate predicate over the social network is also defined as a \textit{social rule}.

\subsection{Definition of biases for rules modelling peer effects}
A \textit{language bias} defines the space of hypotheses explored by the learning algorithm. It defines syntactic restrictions defining which rules are of interest.

In this work, we introduce three biases tailored to filter out rules that do not capture meaningful social influence patterns.
Let $R$ be a set of closed and connected rules of the form $r: B \Rightarrow H$, where $B$ is the conjunction of body atoms and $H$ is the head atom.
A relational predicate $p \in P_{\mathit{Social}}$ can be symmetric (e.g., $\mathit{VisitEO}$, for Visiting Each Other) or asymmetric (e.g., $\mathit{hasFriend}$).

\subsubsection{Bias $B_1$ --- No constants in social predicates}
Bias $B_1$ removes rules in which relational predicates (i.e., social links) involve individual constants. Such rules describe behaviors tied to specific individuals and cannot be generalized to the population. Formally:
\begin{equation*}
  B_1(R) \;=\;
  \bigl\{\, r \in R \;\big|\;
    \forall\, B_i(X,Y) \in B
    \;\text{s.t.}\; B_i \in P_{\mathit{Social}},\;
    X \notin \mathit{Ind}
    \;\text{and}\;
    Y \notin \mathit{Ind}
  \,\bigr\}.
\end{equation*}

\subsubsection{Bias $B_2$ --- Valid influence paths}
Bias $B_2$ ensures that rules follow valid \emph{influence paths}.
Valid influence paths are defined by a set $\mathit{Infl}$ of Horn rules all concluding on the predicate $\mathit{Influence}$.
The bias $B_2$ is defined as follows:
\begin{equation*}
  B_2(R) = \bigl\{ r \in R \mid H=p(Y_0,\_),\;
  \forall\, Y_i \in \mathit{VarsInd}(B),\; B, \mathit{Infl} \models \mathit{Influence}(Y_i,Y_0) \bigr\}
\end{equation*}
where $\mathit{VarsInd}(B)$ denotes the variables appearing as arguments in the atoms of $B$. It means  that variables describing individuals must belong to a path that respects the influence specifications defined by $\mathit{Infl}$.

Let us consider the asymmetric relationship $\mathit{hasFriend} \in P_{\mathit{Social}}$ (i.e., in many contexts, social links are collected using forms, and when one person declares its list of friends, some of these friends do not cite this person back). One can define as a valid influence path the following rule $\mathit{hasFriend}(A,G) \Rightarrow \mathit{Influence}(G,A)$, meaning that if $A$ has a friend $G$, then $G$ potentially influences $A$.
Indeed, the influence associated with $\mathit{hasFriend}(A,G)$ is directed from the person $G$ to $A$, the behavior prediction is made for $A$ (i.e., the influenced), whereas the influence comes from $G$ (the influencer). Given the following rule:
\begin{equation*}
  \mathit{Gender}(I_1,\mathit{female)},\; \mathit{Speak}(I_1,\mathit{english}),\; hasFriend(I_1,I_2)\;
  \;\Rightarrow\; \mathit{Speak}(I_2,\mathit{english}).
\end{equation*}
we cannot derive $\mathit{Influence(I_1,I_2)}$ from the body of the rule and $\mathit{hasFriend}(A,G) \Rightarrow \mathit{Influence}(G,A)$, it must therefore be discarded.

If the social predicate considered is symmetric (for instance $\mathit{VisitEO}$) and its instances in the graph are indeed symmetric, $\mathit{Infl}$ allows defining a canonical and non-redundant set of rules. Given $\mathit{Infl}$ as the single rule $\mathit{VisitEO}(X,Y) \Rightarrow \mathit{Influence}(X,Y)$, the rule $\mathit{Speak}(X,\mathit{English}), \mathit{VisitEO}(X,Y) \Rightarrow \mathit{Speak}(Y,\mathit{english})$ respects $\mathit{Infl}$, whereas $\mathit{Speak}(X,\mathit{english}), \mathit{VisitEO}(Y,X) \Rightarrow \mathit{Speak}(Y,\mathit{english})$ does not.

Furthermore, the following rule is not relevant, since $I_1$ and $I_2$ are not linked by a social link (no valid influence path, relying on the $\mathit{hasFriend}$ relationship) but only share a common property (their gender):
\begin{equation*}
  \mathit{Gender}(I_1,G),\; \mathit{Speak}(I_1,\mathit{english}),\; \mathit{Gender}(I_2,G)
  \;\Rightarrow\; \mathit{Speak}(I_2,\mathit{english}).
\end{equation*}

In this paper, since we study direct peer influence only, given a social predicate $p(X,Y)$ (symmetric or not), $\mathit{Infl}$ is restricted to a single rule: $p(X,Y) \Rightarrow \mathit{Influence}(X,Y)$.

\subsubsection{Bias $B_3$ --- Body must contain at least one non-social predicate for each peer}
Bias $B_3$ ensures that the rule body includes at least one predicate that is not social for each peer. Rules that express the existence of a peer without describing its specificities do not capture interpretable peer effects.
Formally:

\begin{flalign*}
B_3(R) \;=\; \bigl\{\, r \in R \;\big|\;
& H = p(Y_0,\_), \\
& \forall\, Y_i \neq Y_0 \in \mathit{VarsInd}(B),
 \exists\, B_i(Y_i,\_) \in B \;\text{s.t.}\; B_i \notin P_{\mathit{Social}}
\,\bigr\}
\end{flalign*}

For example, $\mathit{hasFriend}(A,G),\; \mathit{hasFriend}(G,A) \Rightarrow \mathit{Speak}(A,\mathit{english})$ is discarded.

\subsection{Detection of a peer effect based on social and simple rules}
\label{sec:detection}
To detect peer effects, the idea is to learn both simple and social rules and to compare the predictive advantage of two sets of rules: simple rules $\mathcal{R}_{\text{si}}$, social rules $\mathcal{R}_{\text{soc}}$, and the whole set $\mathcal{R}_{\text{tot}} = \mathcal{R}_{\text{soc}} \cup \mathcal{R}_{\text{si}}$.
This allows us to assess whether incorporating peer relationships provides any predictive advantage over using simple rules alone.\\

More precisely, our approach is based on the generation of the complete set of connected and
closed rules concluding on the study variable and satisfying the minimum support and
min-PCA constraints, given a training set.
These rules are then filtered against biases $B_1$, $B_2$ and $B_3$,
yielding $\mathcal{R}_{\text{tot}}$.

Given a set of rules
$R \in \{\mathcal{R}_{\text{si}},\,
\mathcal{R}_{\text{tot}}\}$,
and considering the fact that several, potentially conflicting rules can
classify a given individual of the test set, we select the rule with the highest PCA-confidence score to resolve conflicts.

Given a performance measure \emph{Perf} for this classifier (such as F1-macro or Balanced Accuracy), we say we observe a potential \emph{peer effect} if, for all values of the min-PCA threshold selected in our experiments:
\begin{equation}
  \mathit{Perf}\!\left(\mathcal{R}_{\text{tot}}^{\,\mathit{min\text{-}pca}}\right)
  \gg
  \mathit{Perf}\!\left(\mathcal{R}_{\text{si}}^{\,\mathit{min\text{-}pca}}\right)
  \label{eq:peer_effect_def}
\end{equation}
where $\gg$ denotes a statistically significant improvement, meaning that social rules improve the performance score regardless of the chosen min-PCA threshold.

\section{Experimental Evaluation}

The objective of the experiments is first to evaluate the predictive performance of the rule-based approach PERLE, and then to compare it against baseline methods in terms of predictive performance. We also want to assess whether the results consistently support or refute the presence of peer effects across all approaches.

\subsection{Datasets}

\subsubsection{Dataset Banerjee ($\mathcal{BD}$)}

The dataset $\mathcal{BD}$ is a subset of the Banerjee
dataset~\cite{Banerjee2013}, which tracks microfinance diffusion across rural villages in India. Following~\cite{lambotte2025}, we restrict the sample to 29 villages with complete household characteristics; after excluding 628 isolated nodes (i.e., households without recorded social interactions)
the working sample includes 6,105 households. The binary
target variable \textit{\textbf{participateInMicrofinance}} is heavily imbalanced,
with 18\% of households having adopted microfinance versus 82\% who did not. Household features cover socio-demographic and housing characteristics, including caste, religion, leadership status, and housing conditions such as number of rooms, number of beds, ownership status, and latrine availability.
The social network is constructed from survey data in which households
nominate their peers across up to 13 social links, including, for example,
visiting each other, going to the temple together, lending money, or seeking
advice. Following~\cite{lambotte2025}, we focus on strong ties defined by mutual home visits, resulting in a symmetric network with an average of 6.33 connections per household. Unlike \cite{Banerjee2013}, who adopt a dynamic diffusion perspective, we consider a static setting in which all households are assumed to be informed about the program.

\subsubsection{Dataset MEDSPE ($\mathcal{MD}$)}
\label{dataset}

The dataset $\mathcal{MD}$ originates from the
\href{https://www.medspe.fr/}{MEDSPE} survey, conducted in March 2023 among 9278
sixth-year French medical students. The survey collected students' residency
preferences, expected rank at the \textit{National Ranking Examinations}
(NRE)\footnote{At the end of their sixth year, French medical students sit
the NRE, after which they choose a specialty-location residency position in
rank order, following a serial dictatorship mechanism.}, specialty preference
ratings (10 attributes, scale 0--5), behavioral variables (competitiveness,
risk attitudes, altruism, \ldots), socio-demographic information (age,
gender, having a doctor in the family, current university), and a network
module identifying peers with whom respondents have affinities. After excluding responses with missing values, the final sample
comprises 493 students from 24 universities. Ten variables describing
individual student characteristics were selected for analysis, removing
irrelevant and highly correlated variables.
The \textbf{hasFriend} predicate represents social friendship relations between pairs of students, which are not symmetric (i.e., a cited student does not always cite back). The aim is to predict whether a medical student will choose \textit{General Medicine} over another specialty as his/her top choice,
based on peers' preferences and characteristics. The target variable \textbf{Spe\_fchoice} equals 1 for \textit{General Medicine} (129 students,
26.2\%) and 0 for \textit{Other} (364 students, 73.8\%).

\subsection{Experimental Protocol}
We conduct a 10-fold stratified cross-validation over the nodes of the social graph.
Because individuals in a social graph cannot be considered independent, we implement the following experimental protocol to avoid label leakage between training and test sets. For each training/test split, the class labels of peers belonging to the test set are hidden --- both as direct attributes and when computing aggregate social predicates --- while their other attribute triples and peer links are preserved in the graph. We constructed the social graph in RDF and ran AMIE3~\cite{LajusGS20} with the following parameters: a minimum support corresponding to $1\%$ of each class, a maximum
rule length of 5 atoms (including the head literal), and a minimum PCA-confidence threshold (\textit{min-pca}). Bias $B_1$ was enforced natively by AMIE3 during rule mining via a dedicated configuration parameter that we explicitly set to restrict the use of constants in social predicates. The resulting rules were subsequently filtered using biases $B_2$ and $B_3$, yielding the final rule sets $R_{\text{tot}}$ for each of the 10 training folds.

\begin{itemize}
    \item \textbf{Dataset Banerjee $\mathcal{BD}$:} Since this dataset is heavily imbalanced, the rule miner tends to generate rules almost exclusively for the majority class (\textit{No}), leaving the minority class (\textit{Yes}, households that adopted microfinance) with very low PCA-confidence. To address this, each training fold is balanced via \textbf{stratified undersampling}: all \textit{Yes} households are retained while \textit{No} households are undersampled to a 50/50 ratio, stratified by social degree so that the degree distribution of the labelled training nodes remains as close as possible to that of the full dataset, thereby preserving the relational structure of the training graph. The original network structure is fully preserved --- undersampled nodes remain in the graph with their edges intact, but their labels are excluded from training supervision. The same strategy is applied to all baseline models. Aggregate social predicates are computed using thresholds $\alpha_1 = 10\%$ and $\alpha_2 = 30\%$ (Section~\ref{sec:aggregate_predicates}), yielding \texttt{VisitEO\_partMfinance\_gt10} and \texttt{VisitEO\_partMfinance\_gt30}\footnote{Since the study variable is binary, defining a threshold for one class implicitly covers the other.}.

    Since the random baseline is $50\%$, we evaluate rule sets across \textit{min-pca} $\in \{0.6,\ 0.7,\ 0.8,\ 0.9,\ 1.0\}$.

    \item \textbf{Dataset $\mathcal{MD}$:} For this dataset, aggregate social predicates
    are not computed, as the average number of \textit{hasFriend} links per
    individual is only $1.8$, making degree-based aggregation uninformative.
    Undersampling is not applied either, as the class distribution is not severely
    imbalanced. Since the majority-class baseline reaches $73.8\%$, only
    rules with high predictive confidence are informative; we therefore
    evaluate rule sets across \textit{min-pca} thresholds of
    $\{0.8,\ 0.9,\ 1.0\}$.
\end{itemize}

Performance is reported in terms of Accuracy, Balanced Accuracy (BAcc), F1-macro, and per-class Precision and Recall averaged over the 10 folds. Following the methodology defined in Section~\ref{sec:detection} (Equation~\eqref{eq:peer_effect_def}), we instantiate \emph{Perf} as F1-macro,
as it equally accounts for both classes regardless of class imbalance, and assess statistical significance via a paired Student's $t$-test at $\alpha = 0.05$. Conversely, if
$\text{F1-macro}(\mathcal{R}_{\text{tot}}) \approx \text{F1-macro}(\mathcal{R}_{\text{si}})$,
the peer structure carries no additional predictive signal.

Finally, we compare PERLE against a linear-in-means econometric model and two classification methods with lower interpretability, in order to provide additional evidence regarding the presence or absence of peer effects.

\begin{itemize}
\item[(a)] \textbf{Bramoullé model \cite{bramoulle2009}:} One of the most
widely used models in econometrics is the extended linear-in-means model, in
which each individual's group results from direct, localised interactions
between individuals encoded in an adjacency matrix $G$. In this model, a binary
outcome value $y$ is defined by:
$$y = \alpha + \beta G y + \gamma x + \delta G x + \epsilon, \qquad
E(\epsilon|x, G) = 0$$
where
$G$ is an $n \times n$ row-normalised
adjacency matrix with $G_{ij} = 1/n_i$ if $j$ is a friend of $i$ and 0 otherwise (where $n_i$ is the number of friends of individual $i$), $x$ represents individual characteristics, and $\epsilon$ is an error term. Here, $Gy$ denotes the average outcome of an individual's direct friends (peer behaviour), while $Gx$ denotes the average characteristics of those same friends (peer characteristics).
A key challenge is the endogeneity of the peer behaviour term $Gy$, known as the reflection problem~\cite{Manski1993}: since individuals influence each other simultaneously, it is difficult to disentangle the effect of peers' behavior on one's own behavior from the reverse. To address this, we follow the instrumentation strategy of~\cite{bramoulle2009} (Proposition~1), which uses $G^2x$ --- the average characteristics of friends' friends --- as an instrument for $Gy$, alongside $Gx$ and $x$ as exogenous regressors. The model is estimated by Two-Stage Least Squares (2SLS). A peer effect is detected when the coefficient $\beta$ of the endogenous peer behaviour term $Gy$ is statistically significant, indicating that an individual's outcome is influenced by the average outcome of their direct peers beyond what can be explained by individual and contextual characteristics alone.

\item[(b)] \textbf{KNN:} We test the \textit{k-Nearest Neighbours} (KNN)
algorithm for supervised classification, comparing results obtained with and
without incorporating peers' characteristics and outcomes.
A significant performance gain upon including peer information would indicate
the presence of a peer effect. KNN was tested on both versions of the dataset
with $k \in \{1, 3, 5, \ldots, 15\}$ (odd values only), using
\textit{Euclidean distance} as the similarity measure to identify the nearest
neighbours.

\item[(c)] \textbf{GCN:} We compare our approach against a Graph Convolutional Network (GCN)~\cite{gcn}, which relies on message passing~\cite{gilmer2017neural}, a process in which each node updates its embedding by aggregating and transforming the features of its neighbours. We hypothesize that employing a GCN can help assess the influence of neighboring nodes on a given node, as the fundamental principle of such models is to aggregate information from a node's local neighborhood to learn its representation. To quantify the impact of neighbourhood structure on the node classification task, we compare the performance of the model on the original graph ($\text{GCN}_{\text{orig}}$) with that on a randomly rewired graph ($\text{GCN}_{\text{rand}}$) that preserves the same degree distribution. A single layer is used to restrict information propagation to direct neighbours. A peer effect is detected when $\text{GCN}_{\text{orig}}$ significantly outperforms $\text{GCN}_{\text{rand}}$.

\end{itemize}

\subsection{Results}

\subsubsection{Results on Dataset Banerjee ($\mathcal{BD}$)}
Table~\ref{tab:rules_indiv} shows that social rules ($\mathcal{R}_{\text{soc}}$)
largely dominate (on average across all min-PCA thresholds, $\mathcal{R}_{\text{si}}$
represents only $3$--$6\%$ of retained rules, with no simple rules learned
for min-PCA $\geq 0.8$).

\begin{table}[ht]
\centering
\scriptsize
\caption{\scriptsize
Rule mining statistics on the $\mathcal{BD}$ and $\mathcal{MD}$ datasets across PCA-confidence thresholds (avg.\ over 10 folds). $\bar{r}$: mean rules per individual; $\bar{r}_{\text{soc}}$: mean peer rules per individual; \textbf{Cov.}: percentage of covered individuals.}
\label{tab:rules_indiv}
\setlength{\tabcolsep}{4pt}
\renewcommand{\arraystretch}{1.25}
\resizebox{\linewidth}{!}{%
\begin{tabular}{c S[table-format=5.1] S[table-format=5.1] S[table-format=5.1] S[table-format=4.1] S[table-format=4.1] S[table-format=3.1]
              | c S[table-format=5.1] S[table-format=5.1] S[table-format=5.1] S[table-format=4.1] S[table-format=4.1] S[table-format=3.1]}
\toprule
\multicolumn{7}{c|}{\textbf{$\mathcal{BD}$}}
  & \multicolumn{7}{c}{\textbf{$\mathcal{MD}$}} \\
\cmidrule(lr){1-7}\cmidrule(lr){8-14}
  \textbf{\textit{pca}}
  & $\boldsymbol{|\mathcal{R}_{\text{init}}|}$
  & $\boldsymbol{|\mathcal{R}_{\text{tot}}|}$
  & $\boldsymbol{|\mathcal{R}_{\text{soc}}|}$
  & $\bar{\boldsymbol{r}}$
  & $\bar{\boldsymbol{r}}_{\!\text{soc}}$
  & \textbf{Cov.\%}
  & \textbf{\textit{pca}}
  & $\boldsymbol{|\mathcal{R}_{\text{init}}|}$
  & $\boldsymbol{|\mathcal{R}_{\text{tot}}|}$
  & $\boldsymbol{|\mathcal{R}_{\text{soc}}|}$
  & $\bar{\boldsymbol{r}}$
  & $\bar{\boldsymbol{r}}_{\!\text{soc}}$
  & \textbf{Cov.\%} \\
\midrule
0.6 & 3111.6 & 1427.0 & 1377.6 & 320.4 & 312.9 & 100.0
  & 0.8 & 21194.5 & 7053.4 & 6071.9 & 302.2 & 267.6 & 100.0 \\
0.7 & 1249.4 &  626.9 &  626.0 & 130.3 & 130.2 & 100.0
  & 0.9 & 10796.8 & 3955.2 & 3230.2 & 133.2 & 109.1 & 99.0 \\
0.8 &  426.7 &  205.3 &  205.3 &  65.9 &  65.9 & 89.2
  & 1.0 &  5340.2 & 2317.9 & 1833.2 &  63.6 &  50.0 & 81.1 \\
0.9 &   74.5 &   37.3 &   37.3 &  10.0 &  10.0 & 74.1
  & & & & & & & \\
\bottomrule
\end{tabular}}
\end{table}

Table~\ref{tab:perle_BD_results} reports the classification performance of PERLE across min-PCA-confidence thresholds, comparing $\mathcal{R}_{\text{tot}}$ against $\mathcal{R}_{\text{si}}$. Note that no rules with min-PCA-confidence equal to $1.0$ were induced on this dataset, so the highest threshold reported is \textit{min-pca} $= 0.9$. For all \textit{min-pca} values, $\mathcal{R}_{\text{tot}}$ significantly outperforms $\mathcal{R}_{\text{si}}$, with the gap most pronounced on F1-macro. This is explained by the low confidence of simple rules: $\mathcal{R}_{\text{si}}$ only produces rules at \textit{min-pca} $\leq 0.7$, exclusively for the negative class; rules covering the positive class appear only at \textit{min-pca} $= 0.6$, which selects the rule with the highest PCA-confidence to resolve conflicts (Section~\ref{sec:detection}). Consequently, $\mathcal{R}_{\text{si}}$ alone fails to provide reliable predictions for microfinance participants.

We select \textit{min-pca} $= 0.7$ as our preferred operating point.
Performance at $0.6$ is nearly identical for $\mathcal{R}_{\text{tot}}$, but at $0.7$ each individual is covered by $\sim$130 rules on average versus $\sim$320 at $0.6$, yielding a more interpretable and less redundant rule set. Furthermore, the proportion of individuals covered by conflicting rules (i.e., rules predicting different classes) drops from $94.6\%$ at $0.6$ to $55.6\%$ at $0.7$, and among conflicting individuals, $74\%$ are correctly classified by the highest-PCA-confidence rule, indicating a reliable conflict-resolution signal. Thresholds $\geq 0.8$ yield similar F1-macro scores but incur a notable drop in balanced accuracy and coverage ($89.2\%$ at $0.8$, $74.1\%$ at $0.9$), making $0.7$ the best trade-off between coverage, interpretability, and predictive performance (Table~\ref{tab:rules_indiv}). At \textit{min-pca} $= 0.7$, the rules that effectively classify individuals are predominantly social, confirming that peer network structure is the primary driver of performance --- the participation status of an individual's neighbours is a stronger and more reliable predictor than individual characteristics alone.

\begin{table}[h!]
\scriptsize
\setlength{\tabcolsep}{3pt}
\centering
\caption{\scriptsize PERLE results on $\mathcal{BD}$, 10-fold stratified cross-validation.
$\mathcal{R}_{\text{tot}}^{\,pca}$: complete rule set; $\mathcal{R}_{\text{si}}^{\,pca}$:
simple rules only; at minimum PCA threshold \textit{pca}. Mean\,(std) over 10 folds.
---: no rules inferred. \textbf{Bold}: best per column.}
\label{tab:perle_BD_results}
\resizebox{\linewidth}{!}{%
\begin{tabular}{crrrrrrrr}
\toprule
\textbf{Rule set}
  & $\mathbf{F1\text{-}macro}$ & $\mathbf{Accuracy}$ & $\mathbf{BAcc}$
  & $\mathbf{Prec._{Pos}}$ & $\mathbf{Recall_{Pos}}$
  & $\mathbf{Prec._{Neg}}$ & $\mathbf{Recall_{Neg}}$ \\
\midrule
$\mathcal{R}_{\text{tot}}^{\,0.6}$
  & $\mathbf{0.76\,(0.07)}$ & $\mathbf{0.85\,(0.04)}$ & $\mathbf{0.79\,(0.08)}$
  & $0.55\,(0.10)$ & $\mathbf{0.71\,(0.14)}$
  & $0.93\,(0.03)$ & $\mathbf{0.87\,(0.03)}$ \\
\addlinespace[4pt]
$\mathcal{R}_{\text{si}}^{\,0.6}$
  & $0.50\,(0.06)$ & $0.60\,(0.09)$ & $0.48\,(0.10)$
  & $0.24\,(0.02)$ & $0.31\,(0.14)$
  & $0.85\,(0.01)$ & $0.66\,(0.09)$ \\
\midrule
$\mathcal{R}_{\text{tot}}^{\,0.7}$
  & $\mathbf{0.76\,(0.07)}$ & $\mathbf{0.85\,(0.04)}$ & $\mathbf{0.79\,(0.08)}$
  & $0.55\,(0.10)$ & $\mathbf{0.71\,(0.14)}$
  & $0.93\,(0.03)$ & $\mathbf{0.87\,(0.03)}$ \\
\addlinespace[4pt]
$\mathcal{R}_{\text{si}}^{\,0.7}$
  & $0.05\,(0.06)$ & $0.05\,(0.06)$ & $0.03\,(0.04)$
  & {---} & {---}
  & $0.35\,(0.45)$ & $0.06\,(0.08)$ \\
\midrule
$\mathcal{R}_{\text{tot}}^{\,0.8}$
  & $0.75\,(0.08)$ & $0.78\,(0.04)$ & $0.71\,(0.08)$
  & $\mathbf{0.64\,(0.10)}$ & $0.60\,(0.16)$
  & $0.94\,(0.04)$ & $0.82\,(0.03)$ \\
\addlinespace[4pt]
$\mathcal{R}_{\text{si}}^{\,0.8}$
  & \multicolumn{7}{c}{---} \\
\midrule
$\mathcal{R}_{\text{tot}}^{\,0.9}$
  & $0.43\,(0.01)$ & $0.64\,(0.02)$ & $0.39\,(0.01)$
  & {---} & {---}
  & $\mathbf{0.95\,(0.04)}$ & $0.78\,(0.02)$ \\
\addlinespace[4pt]
$\mathcal{R}_{\text{si}}^{\,0.9}$
  & \multicolumn{7}{c}{---} \\
\bottomrule
\end{tabular}}
\end{table}

Note that similar scores are obtained using a voting classifier. The PERLE
pipeline consists of two phases: rule generation (AMIE3) on a HPC
cluster\footnote{\scriptsize Magi platform, USPN, COMPUTE partition: \url{https://github.com/Nyk0/magi-wiki}}
across all 10 folds in parallel ($\sim$55 min., avg.\ 101{,}728 triples/fold);
and SPARQL-based matching in Stardog followed by classification on an Apple
MacBook Air M4 (10-core, 24\,GB RAM), requiring $\sim$5\,h. in total.

\vspace{-20pt}

\subsubsection{Results on Dataset MedSpe ($\mathcal{MD}$)}
Results on $\mathcal{MD}$ stand in sharp contrast to those on $\mathcal{BD}$.
No significant difference between $\mathcal{R}_{\text{tot}}$ and $\mathcal{R}_{\text{si}}$
is detected by the paired Student's $t$-test (Table~\ref{tab:perle_dm_results});
at \textit{min-pca} $= 0.8$, $\mathcal{R}_{\text{si}}$ even outperforms
$\mathcal{R}_{\text{tot}}$ on F1-macro and balanced accuracy, making
$\mathcal{R}_{\text{si}}^{0.8}$ the best overall configuration. It ensures
full coverage ($100\%$), with $59.6\%$ of individuals unanimously correctly
classified, a conflict rate of $36.3\%$, and among conflicting individuals,
$58\%$ are correctly resolved by the highest-PCA-confidence rule. At
\textit{min-pca} $= 0.9$, coverage remains high ($99\%$) and the conflict
rate drops to $15.2\%$, but F1-macro and balanced accuracy degrade. At
\textit{min-pca} $= 1.0$, coverage falls to $81.1\%$, leaving nearly one
in five individuals unclassified. These results indicate the absence of a
peer effect on $\mathcal{MD}$: individual characteristics alone are
sufficient predictors of medical specialty choice.

\begin{table}[ht]
\scriptsize
\setlength{\tabcolsep}{3pt}
\centering
\caption{\scriptsize PERLE results on $\mathcal{MD}$, 10-fold stratified cross-validation.
$\mathcal{R}_{\text{tot}}^{\,pca}$: complete rule set; $\mathcal{R}_{\text{si}}^{\,pca}$:
simple rules only; at minimum PCA threshold \textit{pca}. Mean\,(std) over 10 folds.
---: no rules inferred. \textbf{Bold}: best per column.}
\label{tab:perle_dm_results}
\resizebox{\linewidth}{!}{%
\begin{tabular}{crrrrrrrr}
\toprule
\textbf{Rule set}
  & $\mathbf{F1\text{-}macro}$ & $\mathbf{Accuracy}$ & $\mathbf{BAcc}$
  & $\mathbf{Prec._{Pos}}$ & $\mathbf{Recall_{Pos}}$
  & $\mathbf{Prec._{Neg}}$ & $\mathbf{Recall_{Neg}}$ \\
\midrule
$\mathcal{R}_{\text{tot}}^{\,0.8}$
  & $0.51\,(0.07)$ & $\mathbf{0.75\,(0.03)}$ & $0.54\,(0.05)$
  & $0.57\,(0.40)$ & $0.10\,(0.09)$
  & $0.75\,(0.02)$ & $\mathbf{0.98\,(0.03)}$ \\
\addlinespace[4pt]
$\mathcal{R}_{\text{si}}^{\,0.8}$
  & $\mathbf{0.59\,(0.15)}$ & $0.72\,(0.19)$ & $\mathbf{0.57\,(0.16)}$
  & $\mathbf{0.65\,(0.29)}$ & $\mathbf{0.26\,(0.15)}$
  & $0.80\,(0.03)$ & $0.89\,(0.22)$ \\
\midrule
$\mathcal{R}_{\text{tot}}^{\,0.9}$
  & $0.51\,(0.07)$ & $\mathbf{0.75\,(0.03)}$ & $0.54\,(0.05)$
  & $0.57\,(0.40)$ & $0.10\,(0.09)$
  & $0.75\,(0.02)$ & $\mathbf{0.98\,(0.03)}$ \\
\addlinespace[4pt]
$\mathcal{R}_{\text{si}}^{\,0.9}$
  & $0.54\,(0.14)$ & $0.69\,(0.18)$ & $0.53\,(0.14)$
  & $0.61\,(0.30)$ & $0.18\,(0.12)$
  & $\mathbf{0.81\,(0.03)}$ & $0.88\,(0.21)$ \\
\midrule
$\mathcal{R}_{\text{tot}}^{\,1.0}$
  & $0.50\,(0.07)$ & $0.74\,(0.03)$ & $0.53\,(0.04)$
  & $0.55\,(0.46)$ & $0.08\,(0.07)$
  & $0.77\,(0.04)$ & $\mathbf{0.98\,(0.03)}$ \\
\addlinespace[4pt]
$\mathcal{R}_{\text{si}}^{\,1.0}$
  & $0.45\,(0.17)$ & $0.63\,(0.22)$ & $0.45\,(0.16)$
  & $0.45\,(0.45)$ & $0.07\,(0.08)$
  & $0.75\,(0.26)$ & $0.83\,(0.29)$ \\
\bottomrule
\end{tabular}}
\end{table}

\vspace{-20pt}

\subsubsection{Comparison with Baseline Methods}
Table~\ref{tab:results} reports the classification performance of all methods on both datasets, evaluated on the same 10 stratified folds to ensure a fair comparison. This allows us to assess whether baseline methods confirm the presence or absence of peer effects observed with PERLE.

\begin{table}[ht]
\centering
\scriptsize
\caption{
\scriptsize
Classification performance of PERLE against baseline methods on $\mathcal{BD}$
and $\mathcal{MD}$. Results are reported as mean\,(std) over 10 folds. For PERLE, we report
the best-performing configuration: \textit{min-pca}~$= 0.7$ for $\mathcal{BD}$ and
\textit{min-pca}~$= 0.8$ for $\mathcal{MD}$. \textbf{Bold} values indicate the best result per column.}
\label{tab:results}
\setlength{\tabcolsep}{4pt}
\renewcommand{\arraystretch}{1.2}
\resizebox{\linewidth}{!}{%
\begin{tabular}{ll|ccc|ccc}
\toprule
\multirow{2}{*}{\textbf{Method}}
  & \multirow{2}{*}{\textbf{Variant}}
  & \multicolumn{3}{c|}{\textbf{$\mathcal{BD}$}}
  & \multicolumn{3}{c}{\textbf{$\mathcal{MD}$}} \\
\cmidrule(lr){3-5}\cmidrule(lr){6-8}
  & & \textbf{Acc.} & \textbf{BAcc} & \textbf{F1-macro}
    & \textbf{Acc.} & \textbf{BAcc} & \textbf{F1-macro} \\
\midrule
\multirow{2}{*}{KNN}
  & $\text{KNN}_{si}$ $(k{=}3)$
  & $0.75\,(0.02)$  & $0.53\,(0.03)$ & $0.52\,(0.02)$
  & $0.71\,(0.04)$  & $0.61\,(0.05)$ & $\mathbf{0.61\,(0.05)}$ \\
  & $\text{KNN}_{total}$ $(k{=}3)$
  & $0.77\,(0.007)$ & $0.57\,(0.02)$ & $0.53\,(0.02)$
  & $0.70\,(0.07)$  & $0.58\,(0.10)$ & $0.58\,(0.10)$ \\
\midrule
\multirow{2}{*}{GCN}
  & $\text{GCN}_{\text{rand}}$
  & $0.53\,(0.05)$ & $0.55\,(0.03)$ & $0.47\,(0.03)$
  & $0.61\,(0.05)$ & $0.63\,(0.05)$ & $0.59\,(0.05)$ \\
  & $\text{GCN}_{\text{orig}}$
  & $0.62\,(0.03)$ & $0.59\,(0.03)$ & $0.54\,(0.03)$
  & $0.61\,(0.05)$ & $\mathbf{0.65\,(0.06)}$ & $0.59\,(0.05)$ \\
\midrule
\multicolumn{2}{l|}{Bramoullé}
  & $0.81\,(0.005)$ & $0.58\,(0.02)$ & $0.46\,(0.009)$
  & $0.66\,(0.05)$  & $0.51\,(0.06)$ & $0.51\,(0.07)$ \\
\midrule
\multirow{2}{*}{PERLE (Ours)}
  & $\mathcal{R}_{si}$
  & $0.05\,(0.06)$ & $0.03\,(0.04)$ & $0.05\,(0.06)$
  & $0.72\,(0.19)$ & $0.57\,(0.16)$ & $0.59\,(0.15)$ \\
  & $\mathcal{R}_{tot}$
  & $\mathbf{0.85\,(0.04)}$ & $\mathbf{0.79\,(0.08)}$ & $\mathbf{0.76\,(0.07)}$
  & $\mathbf{0.75\,(0.03)}$ & $0.54\,(0.05)$ & $0.51\,(0.07)$ \\
\bottomrule
\end{tabular}}
\end{table}

On $\mathcal{MD}$, $\text{KNN}_{si}$ slightly outperforms $\text{KNN}_{tot}$ across all tested values of $k$, and $\text{GCN}_{\text{orig}}$ marginally outperforms $\text{GCN}_{\text{rand}}$, though neither difference is statistically significant. These results are consistent with the absence of any significant peer effect coefficient GY in the Bramoullé estimator (see Table~\ref{tab:reg_coef_db_dm}), and together provide convergent evidence that no peer effect is detectable in this dataset. Furthermore, PERLE and the statistical approach outperform both KNN and GCN classifiers, demonstrating stronger predictive capabilities in this setting.
On $\mathcal{BD}$, a paired Student's $t$-test reveals that $\text{KNN}_{\text{total}}$ significantly outperforms $\text{KNN}_{\text{si}}$, and $\text{GCN}_{\text{orig}}$ significantly outperforms $\text{GCN}_{\text{rand}}$, indicating that peer-related features carry genuine predictive signal. This is corroborated by two complementary sources of evidence: PERLE ($\mathcal{R}_{\text{tot}}$) achieves the best overall performance, far exceeding $\mathcal{R}_{\text{si}}$, which underscores the critical role of network-derived features; moreover, the Bramoullé estimator reports both a significant endogenous peer effect
and a significant contextual effect of $G_{\texttt{nRooms}}$,
indicating that not only do peers' microfinance decisions directly influence an individual's own participation, but the average number of rooms in peers' household is also associated with microfinance uptake (see Table~\ref{tab:reg_coef_db_dm}). Taken together, these results provide strong, multi-method evidence for the presence of a peer effect in $\mathcal{BD}$.

\begin{table}[ht]
\centering
\scriptsize
\caption{
\scriptsize
Bramoullé regression coefficients on the $\mathcal{BD}$ and $\mathcal{MD}$ datasets (significant and marginally significant results only; non-significant variables are omitted).
}
\label{tab:reg_coef_db_dm}
\setlength{\tabcolsep}{5pt}
\begin{tabular}{lrrr|lrrr}
\toprule
\multicolumn{4}{c|}{\textbf{$\mathcal{BD}$}} & \multicolumn{4}{c}{\textbf{$\mathcal{MD}$}} \\
\cmidrule(lr){1-4}\cmidrule(lr){5-8}
\textbf{Variable} & \textbf{Est.} & \textbf{$p$-val} & \textbf{Sig.} &
\textbf{Variable} & \textbf{Est.} & \textbf{$p$-val} & \textbf{Sig.} \\
\midrule
\multicolumn{4}{l|}{\textit{Individual effects}} &
\multicolumn{4}{l}{\textit{Individual effects}} \\
\midrule
\texttt{isMuslim}      & $-0.159$ & $0.041$ & *   &
\texttt{Gender}              & $-0.118$ & $0.035$ & *   \\
\texttt{isScCaste}     & $-0.049$ & $0.027$ & *   &
\texttt{Aff\_spec\_care}     & $-0.093$ & $0.000$ & *** \\
\texttt{hasLatrine}    & $-0.034$ & $0.081$ & .   &
\texttt{Aff\_pat\_contact}   & $\phantom{-}0.044$ & $0.074$ & .   \\
\texttt{isLeaders} & $\phantom{-}0.074$ & $0.000$ & *** &
\texttt{Aff\_care\_vuln}     & $\phantom{-}0.049$ & $0.064$ & .   \\
\texttt{nBeds}         & $-0.025$ & $0.092$ & .   &
\texttt{Aff\_few\_shift}     & $\phantom{-}0.102$ & $0.000$ & *** \\
                       &          &         &     &
\texttt{Aff\_research}       & $-0.051$ & $0.020$ & *   \\
\midrule
\multicolumn{4}{l|}{\textit{Contextual effects} ($G_x$)} &
\multicolumn{4}{l}{\textit{Contextual effects} ($G_x$)} \\
\midrule
$G_{\texttt{nRooms}}$  & $-0.021$ & $0.046$ & *   &
\multicolumn{4}{l}{\textit{None significant.}} \\
\midrule
\multicolumn{4}{l|}{\textit{Endogenous peer effect} ($GY$)} &
\multicolumn{4}{l}{\textit{Endogenous peer effect} ($GY$)} \\
\midrule
$\mathbf{GY}$ & $\mathbf{0.567}$ & $\mathbf{0.000}$ & $\mathbf{***}$ &
\multicolumn{4}{l}{\textit{None significant.}} \\
\bottomrule
\end{tabular}
\end{table}

\vspace{-20pt}

\subsubsection{Analysis of Active Rules on $\mathcal{BD}$}
We analyze the predicates most frequently appearing in the rules of
$\mathcal{R}_{\text{tot}}$ (\textit{min-pca}~$= 0.7$) that were effectively
used to classify individuals, presenting the top-2 predicates for each
category (individual and peer characteristics); results are presented in
Table~\ref{tab:rules_predicates_peer}. These findings are largely consistent
with the Bramoullé regression results (Table~\ref{tab:reg_coef_db_dm}): the
contextual effect of \texttt{numberOfRooms} ($G_{\texttt{nRooms}}$), identified
as significant by the statistical model, is also the most frequently occurring
peer predicate in PERLE's active rules, appearing in rules that cover more than
$50\%$ of classified individuals. Both approaches also agree on the relevance of
\texttt{isSchedCaste} and \texttt{hasLatrine} as individual-level predictors,
appearing as significant individual effects in the regression and as the top-2
individual predicates in PERLE's classification rules. Furthermore, the
endogenous peer effect is reflected in the aggregate predicates
\texttt{VisitEO\_partMfinance\_gt10} and \texttt{VisitEO\_partMfinance\_gt30},
which capture the proportion of peers who adopted microfinance (or not) and
appear among the most frequently used predicates in active rules. However, some
differences emerge: \texttt{numberOfBeds} appears as a frequent peer
characteristic in PERLE's rules but does not reach significance in the Bramoullé
model, reflecting the complementary nature of both approaches in uncovering
predictive signals.

\begin{table}[ht]
\centering
\scriptsize
\caption{\scriptsize
Top-2 predicates appearing in the active peer rules ($\mathcal{R}_{\text{soc}}$,
\textit{min-pca}~$= 0.7$) on the $\mathcal{BD}$ dataset, ranked by number of distinct rules,
separately for individual characteristics and peer characteristics (contextual effects).
\textbf{\#R}: number of distinct rules containing the predicate;
\textbf{\#Ind}: number of test individuals whose best rule contains the predicate (sum over 10 folds).}
\label{tab:rules_predicates_peer}
\setlength{\tabcolsep}{5pt}
\renewcommand{\arraystretch}{1.1}
\resizebox{\linewidth}{!}{%
\begin{tabular}{lrr|lrr|lrr}
\toprule
\multicolumn{3}{c|}{\textbf{Individual characteristics}}
  & \multicolumn{3}{c|}{\textbf{Peer characteristics}}
  & \multicolumn{3}{c}{\textbf{Endogenous peer effect ($GY$)}} \\
\cmidrule(lr){1-3}\cmidrule(lr){4-6}\cmidrule(lr){7-9}
\textbf{Predicate} & \textbf{\#R} & \textbf{\#Ind}
  & \textbf{Predicate} & \textbf{\#R} & \textbf{\#Ind}
  & \textbf{Predicate} & \textbf{\#R} & \textbf{\#Ind} \\
\midrule
\texttt{hasLatrine (No)}    &  37 &  209
  & \multirow{2}{*}{\texttt{numberOfRooms}} & \multirow{2}{*}{178} & \multirow{2}{*}{3460}
  & \texttt{VisitEO\_partMfinance\_gt30 (Yes)}  & 188 & 1005 \\
\texttt{hasLatrine (Yes)}   &  22 &  260 & & &
  & \texttt{VisitEO\_partMfinance\_gt30 (No)} &  35 & 335 \\
\midrule
\texttt{isSchedCaste (Yes)} &  30 &  540
  & \multirow{2}{*}{\texttt{numberOfBeds}} & \multirow{2}{*}{114} & \multirow{2}{*}{2928}
  & \texttt{VisitEO\_partMfinance\_gt10 (No)} & 184 & 5088 \\
\texttt{isSchedCaste (No)}  &  23 &  231 & & &
  & \texttt{VisitEO\_partMfinance\_gt10 (Yes)}  & 27 &  107 \\
\bottomrule
\end{tabular}}
\end{table}

To illustrate, we present two examples of active classification rules (\textbf{R1}, \textbf{R2}), where \texttt{?A} and \texttt{?G} denote rule variables (following AMIE3 notation): \textbf{R1} captures a positive adoption case driven by a peer's leadership status and high microfinance network density, while \textbf{R2} captures a non-adoption pattern based on low network microfinance uptake. Both rules involve the social link \texttt{VisitEO} and
aggregate predicates, confirming the central role of network structure in
microfinance adoption.

{\scriptsize
\begin{align*}
&\textbf{R1:}\ \texttt{isLeader}(?G,\text{Yes}), \texttt{numberOfBeds}(?A,\text{0}), \texttt{VisitEO\_partMfinance\_gt30}(?G,\text{Yes}), \texttt{VisitEO}(?A,?G) \\
&\quad \Rightarrow \texttt{partMfinance}(?A,\text{Yes}) \quad [\text{PCA-conf.} = 0.824,\ \text{support} = 210] \\[6pt]
&\textbf{R2:}\ \texttt{isRentedHouse}(?G,\text{No}), \texttt{VisitEO\_partMfinance\_gt10}(?G,\text{No}), \texttt{VisitEO\_partMfinance\_gt30}(?A,\text{No}), \\
&\quad\texttt{VisitEO}(?A,?G) \Rightarrow \texttt{partMfinance}(?A,\text{No}) \quad [\text{PCA-conf.} = 0.953,\ \text{support} = 102]
\end{align*}
}

The full set of rules and experimental results are available in our
repository\footnote{\url{https://depot.lipn.univ-paris13.fr/ermes_lipn/rules_classifier/-/tree/perle_v1}}.

\section{Conclusion and future work}
We proposed PERLE (Peer Effect Rule LEarning), a rule-mining approach with dedicated language biases and aggregate social predicates for detecting peer effects in social networks. Evaluated on two real-world datasets, results are contrasting: on $\mathcal{BD}$, a strong peer effect is consistently detected, with social rules largely outperforming simple ones; on $\mathcal{MD}$, no peer effect is found. Beyond classification, PERLE produces interpretable rules that explain the behaviour of subpopulations, complementing standard econometric approaches.
Future work includes further analysis of the learned rule sets to generate interpretable explanations of individual behaviours.

\bibliographystyle{splncs04}
\bibliography{biblio.bib}
\end{document}